\documentclass[11pt,letterpaper]{mystyle}

\usepackage[comma,authoryear,compress]{natbib}
\usepackage{graphicx}
\usepackage{subcaption}
\usepackage{booktabs}
\usepackage{amsmath}
\usepackage{amssymb}
\usepackage{amsthm}
\usepackage{algorithm}
\usepackage{algorithmic}
\usepackage{placeins}
\usepackage{listings}
\tcbuselibrary{skins,breakable,listings}

\usepackage{hyperref}
\usepackage{url}
\usepackage{amsmath,amssymb,amsthm}
\usepackage{booktabs}
\usepackage{nicematrix}
\usepackage{graphicx}
\usepackage{mdframed}
\usepackage{multirow}
\usepackage{chngcntr}
\usepackage{enumitem}
\usepackage{wrapfig}

\let\originalfootnoterule\footnoterule
\renewcommand{\footnoterule}{\ifnum\value{page}=1\relax\else\originalfootnoterule\fi}

\newmdenv[
  backgroundcolor=gray!8, linecolor=gray!45, linewidth=0.4pt,
  roundcorner=2pt, innertopmargin=5pt, innerbottommargin=5pt,
  innerleftmargin=6pt, innerrightmargin=6pt, skipabove=6pt, skipbelow=6pt,
  fontcolor=black,
]{promptbox}

\newcommand{\Gold}{\mathcal{Y}^{*}}     
\newcommand{\Fe}{F_{\varepsilon}}

\usepackage{amsmath,amsfonts,bm}

\def\eqref#1{equation~\ref{#1}}

\def\1{\bm{1}}

\DeclareMathAlphabet{\mathsfit}{\encodingdefault}{\sfdefault}{m}{sl}
\SetMathAlphabet{\mathsfit}{bold}{\encodingdefault}{\sfdefault}{bx}{n}

\theoremstyle{plain}

\title{\LARGE Learning Set-Valued Generation for Language Models through Structured Deliberation and Attribution}
\runningtitle{Learning Set-Valued Generation for Language Models through Structured Deliberation and Attribution}

\author{\textbf{Lijinghua Zhang}\textsuperscript{1,*} \quad
\textbf{Wenbo Zhang}\textsuperscript{1,*} \quad
\textbf{Hengrui Cai}\textsuperscript{1} \\
{\footnotesize\textsuperscript{*}These authors contributed equally to this work.} \quad
\textsuperscript{1}University of California, Irvine
}

\hypersetup{
  pdftitle={SODA: Learning Set-Valued Generation through Structured Deliberation and Attribution},
  pdfauthor={Lijinghua Zhang, Wenbo Zhang, Hengrui Cai}
}

\begin{document}

\begin{abstract}
Reinforcement learning with verifiable rewards (RLVR) improves the reasoning capabilities of large language models through outcome-based supervision and has achieved substantial success on tasks with a single verifiable answer.
However, some real-world reasoning tasks call for set-valued generation, which requires a language model to produce a collection whose contents and size depend on the input. 
Evaluation must account for both element correctness and collective properties such as coverage, redundancy, or diversity. 
In such settings, standard group relative policy optimization (GRPO), which assigns a homogeneous advantage to the entire reasoning trajectory, fails to distinguish the heterogeneous contributions of individual components.
To address this limitation, we introduce \textbf{S}tructured \textbf{O}ptimization via \textbf{D}eliberation and \textbf{A}ttribution (SODA), which organizes deliberation around candidate proposal and selection decisions and assigns each decision credit according to its contribution to a task-defined utility.
These credits are computed by rescoring candidate pools and selected sets under local edits, yielding differentiated training signals without additional policy rollouts or a learned critic.
Experiments on set-valued question answering and clinical diagnosis tasks show that SODA consistently improves final-set quality over state-of-the-art methods, with ablations supporting the complementary gains from structured deliberation and fine-grained attribution.



\end{abstract}

\maketitle

\vspace{-\baselineskip}
\section{Introduction}
\label{sec:intro}

\begin{figure}[!t]
    \centering
\includegraphics[width=\linewidth]{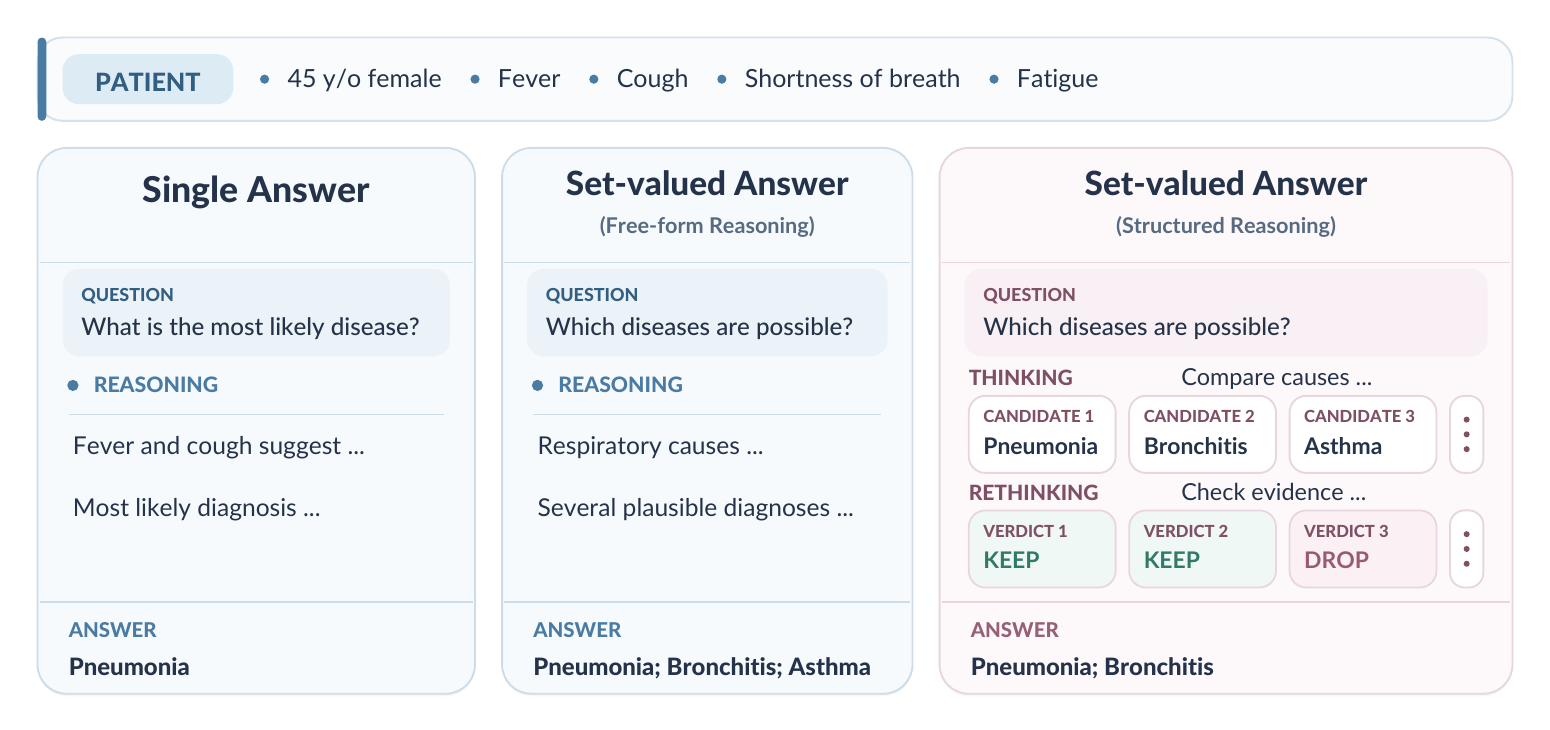}
    \caption{Response structures for single-answer and set-valued generation.}
    \label{fig:example}
\end{figure}

Reinforcement learning with verifiable rewards (RLVR) has achieved substantial success in training large language models (LLMs) for reasoning tasks, particularly those with a single verifiable answer~\citep[see e.g.,][]{shao2024deepseekmath}.
However, many real-world questions call for \textbf{set-valued generation}, which requires a model to produce a collection whose contents and size depend on the input. 
Evaluating such outputs requires considering both the correctness of individual elements and collective properties, such as coverage, redundancy, or diversity.
For example, a set of plausible diagnoses better reflects the uncertainty in a patient's symptoms than a single definitive diagnosis (Figure~\ref{fig:example}).
However, generating such sets remains challenging, as evidenced by recent work~\citep{puri2026mode,hu2026mird} and our motivating study (Section~\ref{sec:motivation}), which shows that zero-shot prompting on the base model alone does not reliably adapt answer-set size to individual inputs.

The reasoning underlying set-valued generation has a natural \textbf{proposal–selection} structure: the model can first propose candidate elements and then decide which to include in the final set.
While standard Group Relative Policy Optimization~\citep[GRPO;][]{shao2024deepseekmath} can directly reward final-set quality, a shared advantage is applied homogeneously across the entire trajectory, failing to distinguish the heterogeneous contributions of individual decisions.
For example, a correct but discarded proposal receives no distinct credit for having been generated, illustrating how useful information in the intermediate reasoning can remain underutilized.
This raises a natural question: 
\par
\begin{samepage}
{\centering
    \textit{Can we exploit the structure of set-valued generation to \\*directly evaluate individual decision contributions and derive fine-grained training signals?}
\par}
\end{samepage}

The structure of set-valued generation provides a basis for fine-grained evaluation through three ingredients:
(1) \textit{identifiable decision units}, which correspond to candidate proposals and inclusion decisions, and can be made explicit as distinct spans through structured deliberation;
(2) \textit{admissible local edits}, which modify a decision while leaving the resulting collection evaluable without regenerating the response;
and (3) \textit{task-defined utilities}, which evaluate the quality of the generated set and can capture different objectives, such as precision and recall in set-valued QA, coverage in software test-suite generation~\citep{10.1145/3663529.3663839}, relevance and diversity in document selection~\citep{sun-etal-2023-chatgpt}.

Building on these structural ingredients, we introduce \textbf{Structured Optimization via Deliberation and Attribution (SODA)}, a GRPO variant for set-valued generation.
As illustrated in Figure~\ref{fig:example}, SODA makes the task's proposal–selection structure explicit in the model's output through a structured prompt, organizing reasoning into two stages:
in the \textbf{thinking} stage, the model reasons about the input in a free-form span and then lists its candidate proposals; 
in the \textbf{rethinking} stage, it considers the full candidate pool in a second free-form span and issues a keep/drop verdict for each candidate. We treat each candidate proposal and the corresponding verdict as a \textbf{decision unit}. 

Making this structure explicit in the output allows otherwise implicit decisions to be individually evaluated and assigned credit. 
For each decision unit, SODA compares the utility of the corresponding candidate pool or selected set before and after a local edit. 
The resulting difference measures the unit's local contribution to collection quality and provides a distinct training signal to its corresponding token span.
For the free-form reasoning spans, we compute group-relative credits from the corresponding stage-level utility scores across responses to the same input.
Both forms of credit are computed from task-defined utility scores without additional policy rollouts or a learned critic.

Our \textbf{contributions} are summarized as follows:
\begin{itemize}[leftmargin=1.5em, nosep]

\item \textit{Conceptually}, our empirical study characterizes the challenges of set-valued generation, which motivates an explicit proposal–selection structure in model outputs to support fine-grained credit assignment.
To our knowledge, we are the first to use the construction of fine-grained training signals as a guiding principle for designing reasoning structures for set-valued generation.

\item \textit{Methodologically}, we introduce SODA, which makes reasoning decisions explicit through structured reasoning and translates their local utility contributions into decision-specific training signals. For the recall- and \(F_1\)-based utilities used in our experiments, we establish theoretical properties showing how these credits align with attainable answer-set quality.

\item \textit{Empirically}, we evaluate SODA on set-valued QA and clinical diagnosis tasks. Results show improved answer-set quality, with ablations supporting the contributions of structured deliberation and fine-grained credit assignment.
\end{itemize}

\subsection{Related Work}
\label{sec:related}

\textbf{Reinforcement Learning with Verifiable Rewards (RLVR).}
Group Relative Policy Optimization (GRPO)~\citep{shao2024deepseekmath} computes group-relative advantages from outcome rewards and broadcasts each response's advantage to all tokens.
Subsequent work identifies optimization issues in this formulation:
\citet{liu2025understanding} remove normalization terms to mitigate length and difficulty biases;
\citet{yu2025dapo} improve training stability through revised clipping, sampling, and loss aggregation.
These refinements improve optimization but still broadcast a single response-level advantage to all tokens, without explicitly distinguishing their contributions within the response.

\noindent\textbf{Fine-grained and Counterfactual Credit Assignment.}
Fine-grained signals can be derived from process reward models~\citep{wang2024mathshepherd}, generative critiques~\citep{zhang2025capo}, reward aggregation~\citep{cheng2025pure}, and model-internal signals~\citep{sheng2026espoentropyimportancesampling,shan2026learningsolutionsselfconditionedcredit,he2026hindsightcreditresidesignedcapacity,jin2026dgpodistributionguidedpolicy}.
Other approaches derive step or process signals through Monte Carlo continuations~\citep{kazemnejad2025vineppo,guo2025segment},
grouping trajectories by shared states or tree
structure~\citep{feng2025groupingroup,ji2026tree},
tracking reference-answer likelihood
improvements~\citep{wang2026discovering,wang2026grpovps},
or contrasting token predictions under different prompts~\citep{li2026guidance}.
An important approach is counterfactual attribution,
which evaluates contributions by comparing original and
modified outcomes.
Related methods use token
perturbations~\citep{li2026outcome}, resampled
continuations~\citep{samanta2026creditassignmentresetslanguage},
or reasoning-path subset
evaluation~\citep{zhang2026parallelshapley}. SODA instead assigns proposal and selection credits by directly rescoring locally edited candidate pools and selected sets, without additional policy rollouts or a learned critic.

\noindent\textbf{Structured Reasoning.}
Prior work uses structure to guide multi-step reasoning and the exploration of solutions through explicit steps~\citep{wei2022chain}, subproblem decomposition~\citep{zhou2023leasttomost}, tree-based exploration~\citep{yao2023tree}, and graph-based aggregation and refinement~\citep{meciej2024graph}.
Other approaches structure the revision of intermediate content
to identify errors and improve initial solutions, using prompted
feedback~\citep{madaan2023selfrefine}, reinforcement learning
for self-correction~\citep{kumar2024score}, reflection and
exploration~\citep{shen2025satori}, and
self-verification~\citep{ma2025s2r}. More closely related, \citet{jiang2026verifiablesubproblems} use an
external LLM to transform reference reasoning chains into verifiable
subproblems and assign advantages to answer spans accordingly. 
SODA makes the proposal–selection structure of set-valued generation explicit to support local attribution through collection-level utility comparisons.

\noindent\textbf{Set-valued Question Answering.}
Set-valued QA requires generating a set of semantically distinct answers whose cardinality varies across questions.
Training-time methods optimize $F_1$~\citep{zhang20262}, elicit answer sets of a fixed size using recall-based rewards~\citep{puri2026mode}, or assign credit to retrieval steps~\citep{shi2026spader}.
Inference-time methods use conformal calibration to construct
answer sets with controlled miscoverage risk~\citep{hu2026mird}. We introduce structured intermediate reasoning into set-valued QA
to support fine-grained credit assignment.

\begin{figure}[!t]
\centering
\includegraphics[width=0.95\linewidth]{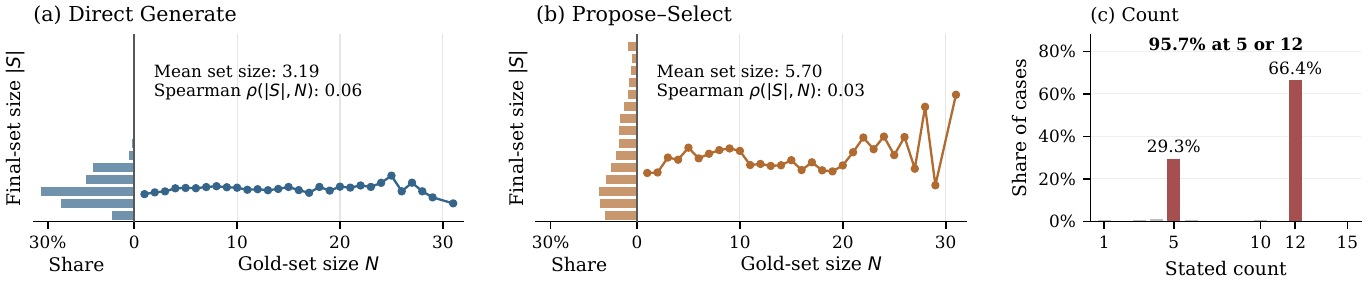}
\caption{Prompting Qwen3-8B on DDXPlus without task-specific training.
\textbf{(a,b)} Final-set sizes under \textit{Direct Generate} and \textit{Propose--Select} prompts. 
\textbf{(c)} Answer counts predicted by the LLM. Without targeted training, LLMs show limited adaptation
of answer-set size to individual questions.}
\vspace{-0.3em}
\label{fig:cardinality}
\end{figure}

\section{Motivating Study: Set Quality and Cardinality under Zero-shot Prompting}
\label{sec:motivation}

In this section, we use zero-shot prompting to examine the challenges of set-valued generation.
We examine how explicit candidate proposal and selection affect model behavior and what limitations remain. 
We use DDXPlus~\citep{tchango2022ddxplus}, a clinical diagnosis dataset where a patient case can admit multiple semantically distinct diagnoses, and evaluate Qwen3-8B under three prompting settings:
(1) \textit{Direct Generate}, in which the model uses free-form reasoning to generate a final answer set, choosing both its contents and size;
(2) \textit{Propose--Select}, in which the model first proposes 15 candidate answers and then assigns each a keep/drop verdict to form the final answer set;
and (3) \textit{Count}, in which the model predicts only the number of valid answers without generating them.
Prompts are provided in
Appendix~\ref{app:motivation-prompts}.

\noindent \textbf{Observation 1: prompting yields limited size adaptation.}
Answer-set sizes from \textit{Direct Generate} correlate weakly
with ground-truth sizes (Figure~\ref{fig:cardinality}a),
while 95.7\% of explicit count predictions are either 5 or 12 (Figure~\ref{fig:cardinality}c). This concentration resembles mode collapse in output cardinality, with the model favoring two answer counts across different inputs.
Together with the weak correlation between generated and ground-truth set sizes, this suggests that the base model does not reliably adapt output cardinality to individual questions through zero-shot prompting alone. 

\noindent \textbf{Observation 2: explicit structure helps, but leaves a gap.} \textit{Propose–Select} improves overall performance (Appendix~\ref{app:prompting-results}) and produces larger and more varied final answer-set sizes than \textit{Direct Generate}, but its final-set size remains weakly associated with gold-set size (Figure ~\ref{fig:cardinality}b).
Thus, explicitly separating proposal and selection produces more varied output sizes, but this increased variation does not translate into reliable adaptation to individual inputs.

\noindent \textbf{Implication: from structured deliberation to targeted learning.}
These observations suggest that making proposal and selection explicit at inference time is not sufficient for reliable adaptation. This explicit structure provides a way to distinguish two sources of missing answers: failure to propose a valid candidate and failure to include it in the final set. This motivates using set-level utilities to derive separate training signals for candidate proposal and selection.

\section{SODA for Set-Valued Generation}
\label{sec:method}

To address the limitations identified in Section~\ref{sec:motivation}, we propose \textbf{S}tructured \textbf{O}ptimization via \textbf{D}eliberation and \textbf{A}ttribution (SODA), which provides finer-grained training signals for each candidate proposal and selection.

\subsection{Task and Structured Generation}
\label{sec:setup}
\label{sec:generation}

\begin{wrapfigure}{r}{0.43\textwidth}
  \centering
  \includegraphics[width=\linewidth]
    {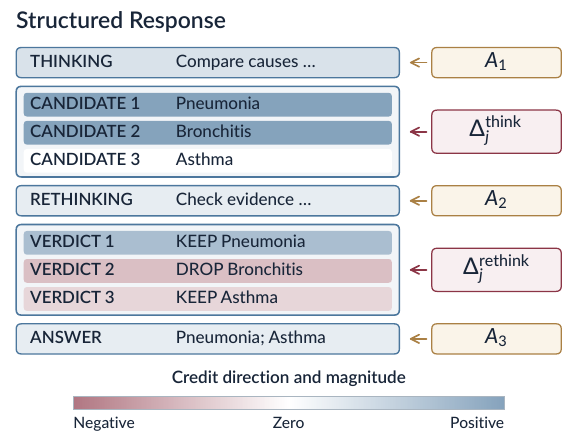}

    \caption{Credit assignment in SODA. The reference answers are Pneumonia and Bronchitis.}
  \label{fig:framework}
\end{wrapfigure}

Given an input \(q\) and a candidate budget \(M\), SODA uses a structured prompt to make the task's proposal--selection structure explicit in the model's output. As shown in Figure~\ref{fig:framework}, the policy \(\pi_\theta(\cdot\mid q)\) generates a response \(y\) organized as follows:
{\small
\begin{equation*}
y=\Bigl(
\underbrace{h^{\mathrm{think}},u_1,\ldots,u_M}_{\text{Thinking stage}},
\underbrace{h^{\mathrm{rethink}},v_1,\ldots,v_M}_{\text{Rethinking stage}},
h^{\mathrm{outcome}}
\Bigr),
\end{equation*}
}%
where $h$ terms denote text spans for reasoning and reporting the outcome, $u_j$ and $v_j$ denote the proposal of candidate $j$ and the verdict on its inclusion, respectively.

Specifically, in the \textbf{thinking} stage, the model reasons about the input in a free-form span $h^{\mathrm{think}}$ and proposes a candidate pool $\mathcal U=(u_1,\ldots,u_M)$.
In the \textbf{rethinking} stage, it jointly considers these candidates in $h^{\mathrm{rethink}}$ and produces verdicts $\mathcal V=(v_1,\ldots,v_M)$, where $v_j\in\{\mathrm{keep},\mathrm{drop}\}$ indicates whether to include $u_j$.
The candidates marked keep form an indexed subcollection $S$, reported in $h^{\mathrm{outcome}}$.
The prompt fixes $M$, while the model determines the final-set size $|S|$. We treat each candidate proposal $u_j$ and each verdict $v_j$ as a separate \textit{decision unit}.

\subsection{Utility-Based Local Credits for Decision Units}
\label{sec:credit}

\Needspace{0.36\textheight}

Let $U_{\mathrm{think}}(\mathcal U)$ and $U_{\mathrm{rethink}}(\mathcal U,\mathcal V)$ be task-defined utility functions that score the candidate pool and its selected subcollection, respectively. 
Local edits act on the candidate pool or selected subset extracted from a response, and we compare set utilities before and after each edit and assign the difference to the corresponding decision-unit span in the original response.

\noindent \textbf{Thinking-unit credit.}
Let $\mathcal U_{-j}$ denote the candidate collection after removing
$u_j$.
The credit measures the utility lost upon removal.
A positive value rewards content that contributes beyond
what the remaining collection provides:
{\small
\begin{equation}
\label{eq:proposal-credit}
\Delta_j^{\mathrm{think}}
=
U_{\mathrm{think}}(\mathcal U)
-
U_{\mathrm{think}}(\mathcal U_{-j}).
\end{equation}}

\noindent \textbf{Rethinking-unit credit.}
For each verdict $v_j$, let $\widetilde v_j$ be the opposite verdict: keep becomes drop, and drop becomes keep. Holding $\mathcal U$ and all other
rethinking units fixed, define
\(\mathcal V^{(j)}
=
(v_1,\ldots,\widetilde v_j,\ldots,v_M).\)
Positive credit favors the observed decision over the specified
alternative; negative credit identifies an improving replacement.
The corresponding credit is
{\small
\begin{equation}
\label{eq:selection-credit}
\Delta_j^{\mathrm{rethink}}
=
U_{\mathrm{rethink}}(\mathcal U,\mathcal V)
-
U_{\mathrm{rethink}}(\mathcal U,\mathcal V^{(j)}).
\end{equation}}
\!Both credits are computed by directly rescoring structured
objects, without regenerating downstream text, additional
policy rollouts, or a learned critic.
They are applied to the corresponding unit spans in the
original response without group centering.

\subsection{Stage-Level Credits and Policy Optimization}
\label{sec:stage-credit}

The remaining free-form spans receive group-relative credits. For each input $q$, we sample $G$ responses from the current policy. For response $g$, task-defined utility scores $r_{1,g}$, $r_{2,g}$, and $r_{3,g}$ measure the overall quality of the intermediate collection, the reconsidered result, and the final output, respectively. Stage-level scores may use same or different utilities from local credits, depending on needs. 

Following \citet{liu2025understanding}, we mean-center these scores within each group to derive the group-relative credits, $A_{1,g}$, $A_{2,g}$,
and $A_{3,g}$, and assign them to $h^{\mathrm{think}}$, $h^{\mathrm{rethink}}$, and
$h^{\mathrm{outcome}}$, respectively:
{\small
\begin{equation}
\label{eq:stage-advantages}
A_{k,g}
=r_{k,g}
-1/G\sum\nolimits_{g'=1}^G r_{k,g'},
\qquad k\in\{1,2,3\}.
\end{equation}}

\paragraph{Policy optimization.}
\label{sec:loss}

For response $g$, each token receives an advantage according to its enclosing span:
free-form spans receive the corresponding group-relative
credit $A_{k,g}$, while decision-unit spans receive
$\Delta_{g,j}^{\mathrm{think}}$ or
$\Delta_{g,j}^{\mathrm{rethink}}$. Figure~\ref{fig:framework} illustrates this assignment.
Following the formulation of GRPO~\citep{shao2024deepseekmath}, these token-level advantages weight an importance-sampling
policy objective. The loss formulation and implementation
details are provided in Appendix~\ref{app:policy-update}.

\subsection{Utilities Used in Main Experiments}
\label{sec:set-utilities}

While task-defined utilities can capture different objectives in set-valued generation, our experiments focus on precision and recall, two central measures of answer-set quality. We use candidate-pool recall to encourage coverage and final-set \(F_1\) to balance precision and recall.

For an input $q$, let $\Gold_q$ be its reference set and $N=|\Gold_q|\geq 1$. We use maximum one-to-one matching between candidate
entries and reference answers: each candidate and each
reference answer can participate in at most one matched pair. Matching is recomputed after each local edit.
For a candidate collection $A$, let $\mathrm{TP}(A)$ denote
the maximum number of such pairs with $\Gold_q$. To allow distinguishing answer-set sizes when no answer is matched, we use a smoothed $F_1$ score with a smoothing constant $\varepsilon>0$:
{\small
\begin{equation*}
\label{eq:f}
\Fe(A)
=
\frac{2\,\mathrm{TP}(A)+\varepsilon}
     {|A|+N+\varepsilon}.
\end{equation*}}

\noindent \textbf{Thinking-unit credits.}
We use $U_{\mathrm{think}}(\mathcal U)=\mathrm{TP}(\mathcal U)/N$
to measure candidate-pool recall, so positive credit rewards
additional coverage rather than correctness alone.
Removing candidate $u_j$ yields
{\small
\begin{equation}
\label{eq:qa-proposal-credit}
\Delta_j^{\mathrm{think}}
=
\frac1N\left[\mathrm{TP}(\mathcal U)-\mathrm{TP}(\mathcal U_{-j})\right].
\end{equation}}

\noindent \textbf{Rethinking-unit credits.}
We use $U_{\mathrm{rethink}}(\mathcal U,\mathcal V)=F_\varepsilon(S)$
to evaluate the final answer set, so negative credit identifies
a keep/drop decision whose flip improves answer-set quality.
Let $S^{(j)}$ denote the selection obtained by reversing $v_j$,
removing entry $j$ if kept and adding it if dropped:
{\small
\begin{equation}
\label{eq:qa-selection-credit}
\Delta_j^{\mathrm{rethink}}
=
\Fe(S)-\Fe(S^{(j)}).
\end{equation}}

\noindent \textbf{Free-form span credits.}
We score $h^{\mathrm{think}}$ by the \emph{candidate-pool ceiling},
the best answer-set $F_\varepsilon$ attainable from its candidate
pool, placing candidate-pool potential and final answer quality
on a common utility scale:
{\small
\begin{equation*}
C(\mathcal U)
=
\max_{S\subseteq\mathcal U} F_\varepsilon(S)
=
\frac{2\,\mathrm{TP}(\mathcal U)+\varepsilon}
     {\mathrm{TP}(\mathcal U)+N+\varepsilon}.
\end{equation*}}

For a consistent response, we score both $h^{\mathrm{rethink}}$ and $h^{\mathrm{outcome}}$ by $\Fe(S)$, measuring the quality of the final answer set. Thus, the three scores are
{\small
\begin{equation}
    r_{1,g}=C(\mathcal U_g),\qquad
r_{2,g}=r_{3,g}=\Fe(S_g).
\end{equation}
}

Centering these scores according to
Equation~\ref{eq:stage-advantages} gives the credits
$A_{1,g}$, $A_{2,g}$, and $A_{3,g}$ for the corresponding
free-form spans.

\section{Experimental Results}
\label{sec:exp}

\subsection{Experimental Setup}
\label{sec:setup-exp}

\textbf{Datasets.}
We train separate policies on four datasets:
DDXPlus~\citep{tchango2022ddxplus}, our primary benchmark of
synthetic patient cases with symptoms, medical history, and
diagnosis annotations;
ProtoQA~\citep{boratko-etal-2020-protoqa} for commonsense QA;
BioASQ~\citep{krithara2023bioasq} for biomedical QA; and
MIMIC-III~\citep{johnson2016mimic} for ICD-9 diagnosis coding
from discharge summaries.
All predictions are normalized before matching.
DDXPlus and ProtoQA use no additional alias mappings,
BioASQ uses official aliases, and MIMIC-III lists
diagnosis titles associated with ICD-9 codes in the prompt.
Preparation, matching, and prompt details are provided in
Appendix~\ref{app:datasets}. To assess sensitivity to answer wording, we additionally conduct a semantic evaluation on ProtoQA, which has no alias table, in Appendix Table~\ref{tab:semantic-evaluation}.

\noindent \textbf{Training.}
Our main experiments use Qwen3-8B with 32 questions per batch, 8 responses per question, and 15 candidates for structured generation. Full configurations are provided in
Appendix~\ref{app:training}. We also report results with a candidate budget of 10 in Appendix Table~\ref{tab:candidate-budget-m10}.

\noindent \textbf{Baselines.}
We first evaluate the untrained base model under both direct and structured prompting. We compare SODA with five trained baselines (configurations are provided in
Appendix~\ref{app:baselines}):
\begin{itemize}[leftmargin=1.5em, nosep]
    \item \textbf{GRPO (direct)} generates the final answer set
    directly, using outcome-only supervision.

    \item \textbf{GRPO (structured)} uses the same thinking/rethinking
    structure and candidate budget as SODA, but retains
    outcome-only supervision with a shared response-level advantage.

    \item \textbf{Fixed-$K$}~\citep{puri2026mode} optimizes recall while requiring
    exactly $K$ distinct answers. We train separate policies
    at $K\in\{6,9,12\}$.

    \item \textbf{GRPO-$\lambda$}~\citep{parthasarathi2025grpolambda}
    uses eligibility traces over token log-probabilities for credit assignment,
    with the same response structure and candidate budget as SODA.

    \item \textbf{OAR-G}~\citep{li2026outcome} assigns token-level
    credit using outcome-sensitivity signals, with the same response structure and candidate budget as SODA.
\end{itemize}

\begin{table}[t]
\centering
\small
\setlength{\tabcolsep}{3.5pt}
\renewcommand{\arraystretch}{1.12}
\caption{Results on DDXPlus with Qwen3-8B.
A dash ($-$) indicates undefined metrics: pool recall for
methods without candidate proposal and Spearman $\rho$ for
constant-size outputs. Throughout the tables, bold and underlined values indicate the best and second-best quality and correlation scores.}
\label{tab:main-results}
\begin{tabular*}{\linewidth}{@{\extracolsep{\fill}}lcccccc@{}}
\toprule
& Proposal quality
& \multicolumn{3}{c}{Answer-set quality}
& \multicolumn{2}{c}{Set-size behavior} \\
\cmidrule{2-2}
\cmidrule{3-5}
\cmidrule{6-7}
Method
& Pool recall
& $F_1$ & Precision & Recall
& Mean $|S|$ & Spearman $\rho$ \\
\midrule
\multicolumn{7}{@{}l}{\textit{Without task-specific training}} \\
Direct generation
& $-$
& 0.15041 & 0.28971 & 0.1324 & 3.12.99 & 0.064 \\
Structured generation
& 0.276
& 0.171 & 0.270 & 0.180 & 5.70 & 0.03 \\
\midrule
\multicolumn{7}{@{}l}{\textit{With task-specific training}} \\
Fixed $K=6$
& $-$
& 0.481 & 0.636 & 0.469 & 6.00 & $-$ \\
Fixed $K=9$
& $-$
& 0.478 & 0.524 & 0.546 & 9.00 & $-$ \\
Fixed $K=12$
& $-$
& 0.447 & 0.434 & \textbf{0.588} & 12.00 & $-$ \\
GRPO (direct)
& $-$
& \underline{0.576} & 0.760 & 0.492 & 6.01 & \underline{0.87} \\
GRPO (structured)
& 0.507
& 0.531 & 0.707 & 0.459 & 5.91 & 0.81 \\
GRPO-$\lambda$ (structured)
& 0.472
& 0.524 & 0.760 & 0.430 & 5.10 & 0.83 \\
OAR-G (structured)
& \underline{0.522}
& 0.561 & \underline{0.764} & 0.476 & 5.84 & 0.84 \\
SODA
& \textbf{0.628}
& \textbf{0.657} & \textbf{0.821} & \underline{0.580}
& 6.48 & \textbf{0.89} \\
\bottomrule
\end{tabular*}
\end{table}

\noindent \textbf{Evaluation.}
We generate one response per question and evaluate the resulting set along complementary dimensions: candidate-pool recall measures proposal coverage; precision, recall, and unsmoothed $F_1$ measure final-set quality against the reference set; and mean output size and Spearman correlation ($\rho$) between predicted and reference set sizes characterize cardinality adaptation. 

\subsection{Main Results}
\label{sec:main}
\label{sec:generalization}

We first compare SODA with the full baseline suite on
DDXPlus, then evaluate its performance across additional datasets
and base models.
Each setting uses separately trained policies.

\noindent \textbf{Comparison with baselines on DDXPlus.}
Table~\ref{tab:main-results} shows that SODA achieves
the highest pool recall, final-set $F_1$, precision, and
cardinality correlation among the evaluated methods.
Its final-set recall is slightly below Fixed $K=12$, which is constrained to return
more answers per question. Notably, structured generation outperforms direct generation before
training, yet GRPO (structured) underperforms GRPO (direct)
after training.
One possible explanation is that structured intermediate
reasoning creates opportunities for candidate exploration
and reconsideration, but shared outcome-level credit provides
limited guidance for learning these distinct decisions.
The improvement of SODA over GRPO (structured) supports
the value of decision-specific credit assignment for learning
to use the proposal--selection structure effectively.

\noindent \textbf{Results across datasets.}
Table~\ref{tab:dataset-results} reports results with Qwen3-8B on
ProtoQA,
BioASQ, and
MIMIC-III.
SODA achieves better proposal and final answer-set quality on all three datasets.
Cardinality correlation also improves on ProtoQA and MIMIC-III.
On BioASQ, despite lower cardinality correlation,
SODA improves precision while maintaining similar
recall, yielding better answer-set quality.

\begin{table}[t]
\centering
\small
\setlength{\tabcolsep}{3.5pt}
\renewcommand{\arraystretch}{1.12}
\caption{Results across additional datasets with Qwen3-8B.}
\label{tab:dataset-results}
\begin{tabular*}{\linewidth}{@{\extracolsep{\fill}}llcccccc@{}}
\toprule
& & Proposal quality
& \multicolumn{3}{c}{Answer-set quality}
& \multicolumn{2}{c}{Set-size behavior} \\
\cmidrule{3-3}
\cmidrule{4-6}
\cmidrule{7-8}
Dataset & Method
& Pool recall
& $F_1$ & Precision & Recall
& Mean $|S|$ & Spearman $\rho$ \\
\midrule
\multirow{2}{*}{ProtoQA}
& GRPO (structured)
& 0.445 & 0.312 & 0.347 & 0.309 & 4.11 & 0.090 \\
& SODA
& \textbf{0.493} & \textbf{0.332}
& \textbf{0.388} & \textbf{0.313}
& 3.74 & \textbf{0.112} \\
\midrule
\multirow{2}{*}{BioASQ}
& GRPO (structured)
& 0.308 & 0.224 & 0.241 & 0.227 & 2.17 & \textbf{0.738} \\
& SODA
& \textbf{0.398} & \textbf{0.242}
& \textbf{0.285} & \textbf{0.230}
& 1.55 & 0.630 \\
\midrule
\multirow{2}{*}{MIMIC-III}
& GRPO (structured)
& 0.714 & 0.551 & 0.548 & 0.620 & 4.89 & 0.659 \\
& SODA
& \textbf{0.860} & \textbf{0.606}
& \textbf{0.599} & \textbf{0.679}
& 5.14 & \textbf{0.699} \\
\bottomrule
\end{tabular*}
\end{table}

\noindent \textbf{Results across base models.}
We further evaluate SODA using gpt-oss-20b and
Qwen3-30B-A3B on DDXPlus (Table~\ref{tab:model-transfer}).
The consistent gains over outcome-only GRPO with structured responses across all three
base models support the effectiveness of fine-grained credit
assignment for set-valued generation across model families
and sizes. Additional comparisons with direct GRPO on MIMIC-III and Qwen3-30B-A3B are reported in Appendix~\ref{app:direct-grpo-generalization}.

\begin{table}[t]
\centering
\small
\setlength{\tabcolsep}{3.5pt}
\renewcommand{\arraystretch}{1.12}
\caption{Results across additional base models on DDXPlus.}
\label{tab:model-transfer}
\begin{tabular*}{\linewidth}{@{\extracolsep{\fill}}llcccccc@{}}
\toprule
& & Proposal quality
& \multicolumn{3}{c}{Answer-set quality}
& \multicolumn{2}{c}{Set-size behavior} \\
\cmidrule{3-3}
\cmidrule{4-6}
\cmidrule{7-8}
Model & Method
& Pool recall
& $F_1$ & Precision & Recall
& Mean $|S|$ & Spearman $\rho$ \\
\midrule
\multirow{2}{*}{gpt-oss-20b}
& GRPO (structured)
& 0.321 & 0.286 & \textbf{0.552} & 0.228 & 3.01 & 0.297 \\
& SODA
& \textbf{0.552} & \textbf{0.407}
& 0.419 & \textbf{0.490}
& 10.22 & \textbf{0.307} \\
\midrule
\multirow{2}{*}{Qwen3-30B-A3B}
& GRPO (structured)
& 0.250 & 0.193 & 0.575 & 0.139 & 1.54 & 0.094 \\
& SODA
& \textbf{0.567} & \textbf{0.500}
& \textbf{0.622} & \textbf{0.480}
& 6.35 & \textbf{0.589} \\
\bottomrule
\end{tabular*}
\end{table}

\subsection{Ablation Studies}
\label{sec:ablation}

\begin{table}[t]
\centering
\small
\setlength{\tabcolsep}{3.5pt}
\renewcommand{\arraystretch}{1.18}
\caption{Ablation of local credits on DDXPlus with Qwen3-8B.
A checkmark ($\checkmark$) indicates that local credits are enabled.
The gray row marks SODA.}
\label{tab:credit-configurations}
\begin{NiceTabular*}{\linewidth}{@{\extracolsep{\fill}}cccccccc@{}}
\CodeBefore
  \rowcolor{gray!15}{6}
\Body
\toprule
\multicolumn{2}{c}{Local credit}
& Proposal quality
& \multicolumn{3}{c}{Answer-set quality}
& \multicolumn{2}{c}{Set-size behavior} \\
\cmidrule{1-2}
\cmidrule{3-3}
\cmidrule{4-6}
\cmidrule{7-8}
Thinking & Rethinking
& Pool recall
& $F_1$ & Precision & Recall
& Mean $|S|$ & Spearman $\rho$ \\
\midrule
$-$& $-$ &
0.595
& 0.570 & 0.698 & 0.518 & 6.79 & 0.852 \\
$-$ & $\checkmark$ &
\textbf{0.633}
& 0.614 & 0.754 & \underline{0.559} & 6.98 & 0.860 \\
$\checkmark$ & $-$ &
0.621
& \underline{0.636} & \underline{0.800} & 0.557
& 6.40 & \textbf{0.890} \\
$\checkmark$ & $\checkmark$ &
\underline{0.628}
& \textbf{0.657} & \textbf{0.821} & \textbf{0.580}
& 6.48 & \underline{0.887} \\
\bottomrule
\end{NiceTabular*}
\end{table}

We examine the contributions of local credit assignment on DDXPlus with Qwen3-8B by independently enabling or disabling local credits for the thinking and rethinking units (Table~\ref{tab:credit-configurations}).
When disabled, each unit receives its corresponding stage's group-relative credit; free-form span credits remain unchanged.
Detailed span-level credit assignments are provided in
Appendix Table~\ref{tab:ablation-span-credits}.

Both thinking- and rethinking-unit credits
individually improve answer-set quality.
Combining them yields the highest $F_1$, precision,
and recall, supporting their complementary contributions.
Although using only rethinking-unit credits achieves
slightly higher candidate-pool recall, it does not translate into better final answers.
The full method achieves higher final-answer quality despite slightly lower pool recall, suggesting
more effective selection from the available candidates.

Additional comparisons of centering strategies are reported in Appendix Table~\ref{tab:full-credit-configurations}.
Appendix~\ref{app:reasoning-structure} further compares the proposed two-stage structure with other reasoning structures.

\subsection{Diagnostic Analyses}
\label{sec:analysis}

\textbf{Credit availability under outcome ties.}
We resample responses from each method's checkpoints on a
held-out set and compute token credits under its corresponding credit rule. Sampling details are provided in
Appendix~\ref{app:evaluation}. As shown in Figure~\ref{fig:further-analysis}, as training progresses, credit availability decreases for baselines but remains high for SODA. When all responses to a question receive the same outcome
reward, group centering yields zero outcome-based advantages, thus providing no training signals. By evaluating local changes in set utility, SODA can still assign nonzero local credits.
It can also assign opposite credit signs within a response, distinguishing beneficial from detrimental decisions.
These results show that SODA provides more persistent and differentiated training signals when outcome-level feedback no longer distinguishes sampled responses.

\begin{figure}[t]
\centering
\includegraphics[width=0.95\linewidth]{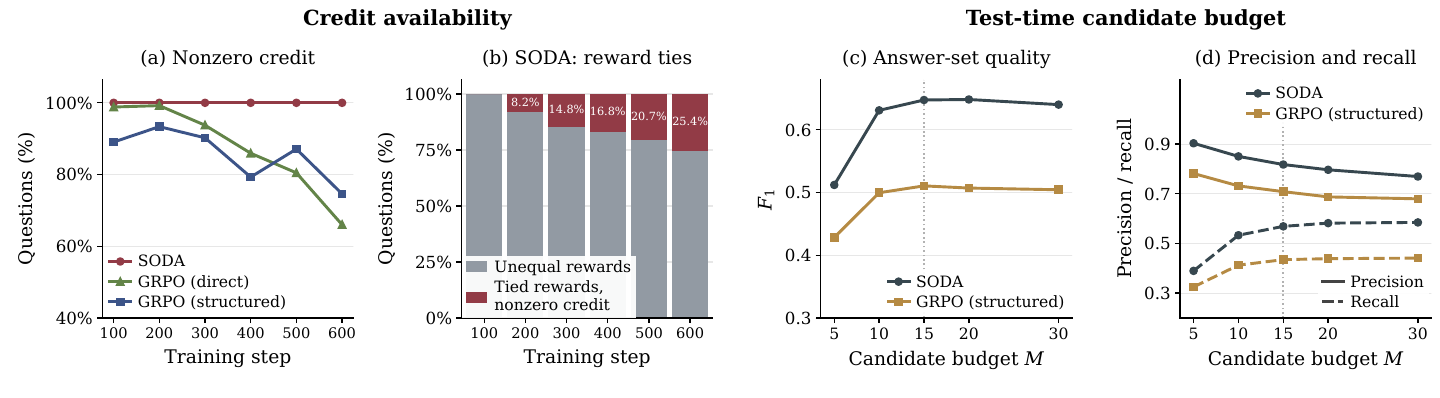}
\caption{Diagnostic analyses on DDXPlus.
\textbf{(a)} Fraction of questions with at least one nonzero token credit.
\textbf{(b)} Decomposition of active questions for
SODA. \textbf{(c,d)} Performance under varying test-time candidate budgets; models are trained with $M=15$ and evaluated without retraining.}
\label{fig:further-analysis}
\end{figure}

\noindent \textbf{Robustness to candidate budgets.}
At inference time, we vary the candidate budget without retraining models.
SODA outperforms the baseline at every tested budget (Figure~\ref{fig:further-analysis}).
Apart from the smallest budget, final-set $F_1$ remains
largely stable: larger pools increase recall while reducing
precision. This stability indicates that the learned proposal and selection behavior remains effective beyond the training budget.  We additionally test sensitivity to training-time budget with $M=10$ and observe stable performance. Detailed results are provided in Appendix Table~\ref{tab:candidate-budget} and~\ref{tab:candidate-budget-m10}.

\section{Conclusion}
\label{sec:conclusion}

We introduce SODA, a GRPO variant for set-valued generation that assigns distinct training signals to candidate proposals and selection decisions. Task-defined utilities measure how each local edit changes candidate-pool or final-set quality, enabling attribution through rescoring without additional policy rollouts or a learned critic. Using pool recall and final-set $F_1$, our experiments show improved answer-set quality across QA and clinical diagnosis tasks, with analyses of coverage, precision, and input-dependent output cardinality.

Our empirical evaluation focuses on reference-based precision and recall. The utility-based formulation permits exploration of other set-level objectives, including diversity or coverage subject to a cost budget, when these properties can be verified on edited collections. Such objectives require further evaluation, and the theoretical properties established here apply to the specified matching and scoring assumptions. All training signals remain derived from collection quality; they do not independently verify the correctness of the free-form reasoning. A further direction is preference-conditioned training, enabling a model to adjust the precision--recall tradeoff to user requirements at inference time.

\bibliography{references}

\appendix

\newpage

\counterwithin{figure}{section}
\counterwithin{table}{section}

\renewcommand{\thefigure}{\thesection.\arabic{figure}}
\renewcommand{\thetable}{\thesection.\arabic{table}}

\section*{Appendix}

The appendix first collects the details needed to reproduce our experiments.
Appendix~\ref{app:method-implementation} specifies span-level credits,
policy optimization, and ablation settings.
Appendix~\ref{app:experimental-setup} describes dataset preparation,
training configurations, baseline implementations, evaluation protocols,
and computational resources.
Appendix~\ref{app:prompts} provides full prompts and response formats.
Finally, Appendix~\ref{app:results} presents additional prompting results,
uncertainty estimates, ablations, and test-time candidate-budget analysis.

\section{Method Implementation Details}
\label{app:method-implementation}

This section specifies the span-level credits and policy update used with
Section~\ref{sec:method}, followed by the
credit assignments in the ablation settings. Experimental settings and
baseline implementations appear in Appendix~\ref{app:experimental-setup};
full prompts appear in Appendix~\ref{app:prompts}.

\subsection{Span-Level Credits and Policy Optimization}
\label{app:policy-update}
We use the experimental utility definitions in Section~\ref{sec:set-utilities}.
The structured scoring object consists of the indexed candidates
$\mathcal U=(u_1,\ldots,u_M)$ and their decisions
$\mathcal V=(v_1,\ldots,v_M)$. Thinking-unit credit removes one
candidate index; rethinking-unit credit reverses the corresponding keep/drop
decision while holding the other decisions fixed. Edits change the scoring
object, and credits are assigned to spans in the original response.

\paragraph{Reported-set scoring.}
We compute rethinking and outcome credits from the generated \texttt{FINAL SET}, even when it disagrees with keep/drop verdicts. Appendix~\ref{app:final-set-consistency} compares reported and verdict-reconstructed sets and the corresponding differences in evaluation.

For each input $q$, we sample $G$ responses from $\pi_{\mathrm{old}}$.
For response $g$, each token receives a credit $\alpha_{g,t}$
according to its enclosing span:
\begin{equation}
\label{eq:token-credit}
\alpha_{g,t}
=
\begin{cases}
A_{1,g},
& \text{if } t \text{ belongs to a free-form thinking span},\\
\Delta_{g,j}^{\mathrm{think}},
& \text{if } t \text{ belongs to thinking unit } j,\\
A_{2,g},
& \text{if } t \text{ belongs to a free-form rethinking span},\\
\Delta_{g,j}^{\mathrm{rethink}},
& \text{if } t \text{ belongs to rethinking unit } j,\\
A_{3,g},
& \text{if } t \text{ belongs to the outcome span}.\\
\end{cases}
\end{equation}

We minimize the importance-sampling loss
\begin{equation}
\label{eq:loss}
\mathcal L_q(\theta)
=
-\sum_{g=1}^{G}\sum_{t=1}^{T_g}
\frac{\pi_\theta(y_{g,t}\mid q,y_{g,<t})}
{\pi_{\mathrm{old}}(y_{g,t}\mid q,y_{g,<t})}
\alpha_{g,t},
\end{equation}
where $T_g$ is the response length, $\pi_\theta$ is the current
policy, and $\pi_{\mathrm{old}}$ is the sampling policy.

We train with an importance-sampling
policy objective, without ratio clipping or additional
advantage standardization. Each rollout batch receives
one optimizer update. As shown in Equation~\ref{eq:loss},
the loss sums token-level contributions across each
question's responses without normalization by response
length. 

\subsection{Credit Assignment in Ablation Settings}
\label{app:credit-implementation}
Table~\ref{tab:ablation-span-credits} specifies the signal assigned to
each span. For response $g$, define
\begin{align}
A_{1,g}
&=C(\mathcal U_g)-\frac{1}{G}\sum_{g'=1}^{G}C(\mathcal U_{g'}),
\label{eq:ablation-thinking-credit}\\
A_{2,g}^{\mathrm G}=A_{3,g}^G
&=\Fe(S_g)-\frac{1}{G}\sum_{g'=1}^{G}\Fe(S_{g'}),
\label{eq:ablation-group-credit}\\
A_{2,g}^{\mathrm B}=A_{3,g}^B
&=\Fe(S_g)-\frac{1}{|\mathcal B(g)|}
\sum_{g'\in\mathcal B(g)}\Fe(S_{g'}).
\label{eq:ablation-bucket-credit}
\end{align}
Here $\mathcal B(g)$ is the lower or upper half of the question's
sampled group, ranked by candidate-pool ceiling; ties use stable sort
position. With $G=8$, each bucket contains four responses.
The \textsc{thinking} stage always uses full-group centering. Only the rethinking stage and outcome signals change between Group and Bucket;
$A_{3,g}=A_{2,g}$ under either strategy. Local credits are the raw
utility differences in Equations~\ref{eq:qa-proposal-credit}
and~\ref{eq:qa-selection-credit}, without centering.
No group-standard-deviation normalization is applied.

Each response's free-form spans receive $A_{1,g}$, $A_{2,g}$,
and $A_{3,g}$ in the thinking, rethinking, and outcome stages, respectively.
Enabling a local credit replaces the corresponding unit span's stage-level
credit; it does not add another term. Disabling it leaves the stage-level
credit in place, rather than zeroing the span.

\begin{table}[h]
\centering
\footnotesize
\setlength{\tabcolsep}{2pt}
\renewcommand{\arraystretch}{1.25}
\caption{Span-level credit assignment in the local-credit ablations.
Checkmarks enable local credits for the corresponding unit tokens;
otherwise, those tokens retain their stage-level credit.
The gray row is SODA.
Local credits refer to unit $j$ of response $g$, with $g$ suppressed.}
\label{tab:ablation-span-credits}
\begin{NiceTabular*}{\linewidth}{@{\extracolsep{\fill}}lccccccc@{}}
\CodeBefore
  \rowcolor{gray!15}{6}
\Body
\toprule
& \multicolumn{2}{c}{Local credit}
& \multicolumn{2}{c}{Thinking spans}
& \multicolumn{2}{c}{Rethinking spans}
& Outcome \\
\cmidrule(lr){2-3}
\cmidrule(lr){4-5}
\cmidrule(lr){6-7}
Centering & Think & Rethink
& Free-form & Unit $u_j$ & Free-form & Unit $v_j$ & \\
\midrule
Group & -- & --
& $A_{1,g}$ & $A_{1,g}$
& $A_{2,g}^{\mathrm G}$ & $A_{2,g}^{\mathrm G}$ & $A_{2,g}^{\mathrm G}$ \\
Group & -- & $\checkmark$
& $A_{1,g}$ & $A_{1,g}$
& $A_{2,g}^{\mathrm G}$ & $\Delta_j^{\mathrm{rethink}}$ & $A_{2,g}^{\mathrm G}$ \\
Group & $\checkmark$ & --
& $A_{1,g}$ & $\Delta_j^{\mathrm{think}}$
& $A_{2,g}^{\mathrm G}$ & $A_{2,g}^{\mathrm G}$ & $A_{2,g}^{\mathrm G}$ \\
Group & $\checkmark$ & $\checkmark$
& $A_{1,g}$ & $\Delta_j^{\mathrm{think}}$
& $A_{2,g}^{\mathrm G}$ & $\Delta_j^{\mathrm{rethink}}$ & $A_{2,g}^{\mathrm G}$ \\
\midrule
Bucket & -- & --
& $A_{1,g}$ & $A_{1,g}$
& $A_{2,g}^{\mathrm B}$ & $A_{2,g}^{\mathrm B}$ & $A_{2,g}^{\mathrm B}$ \\
Bucket & -- & $\checkmark$
& $A_{1,g}$ & $A_{1,g}$
& $A_{2,g}^{\mathrm B}$ & $\Delta_j^{\mathrm{rethink}}$ & $A_{2,g}^{\mathrm B}$ \\
Bucket & $\checkmark$ & --
& $A_{1,g}$ & $\Delta_j^{\mathrm{think}}$
& $A_{2,g}^{\mathrm B}$ & $A_{2,g}^{\mathrm B}$ & $A_{2,g}^{\mathrm B}$ \\
Bucket & $\checkmark$ & $\checkmark$
& $A_{1,g}$ & $\Delta_j^{\mathrm{think}}$
& $A_{2,g}^{\mathrm B}$ & $\Delta_j^{\mathrm{rethink}}$ & $A_{2,g}^{\mathrm B}$ \\
\bottomrule
\end{NiceTabular*}
\end{table}

\section{Experimental Setup}
\label{app:experimental-setup}

\subsection{Dataset Preparation}
\label{app:datasets}

For each dataset, we train separate policies on its training
split and evaluate them on its held-out split.
We describe input and reference construction and dataset-specific
matching rules here. Full prompt templates are provided in Appendices \ref{app:response-prompts} and~\ref{app:dataset-inputs}.

\subsubsection{DDXPlus}
\label{app:ddxplus}

We use DDXPlus from the
\texttt{aai530-group6/ddxplus} Hugging Face repository.
After independently shuffling the source training and test
splits with seed 42, we retain 25,000 training cases and
5,000 held-out cases. The main experiments use the first
19,200 training cases without replacement for 600 training steps, in the same order
for all methods.

\noindent \textbf{Input and gold-set construction.}
We convert each case's structured evidence into a
natural-language clinical profile containing age, sex,
symptoms, and antecedents.
The reference answer set is formed from the pathology entries in
\texttt{DIFFERENTIAL\_DIAGNOSIS}. The resulting gold-set sizes have mean 9.21 and range 1--32 in training, and mean 9.28 and range 1--31 in the held-out set.

\noindent \textbf{Answer matching.}
Following the exact-match evaluation setting of \citet{puri2026mode},
we normalize answers by lowercasing text, removing ASCII punctuation
and the articles \texttt{a}, \texttt{an}, and \texttt{the}, and
collapsing whitespace. Both training rewards and DDXPlus evaluation
use normalized exact matching against reference diagnosis labels.
Predictions are matched to reference diagnoses one-to-one,
so each reference diagnosis contributes at most one true positive,
while unmatched predictions remain in the precision denominator.

\subsubsection{ProtoQA}
\label{app:protoqa}

ProtoQA~\citep{boratko-etal-2020-protoqa} contains
commonsense questions with multiple plausible answers.

\noindent  \textbf{Input and gold-set construction.}
We use the source training and validation splits, retaining
8,782 training questions and 980 validation questions for evaluation.

\noindent \textbf{Answer matching.}
Training and evaluation use normalized exact matching:
we lowercase text, remove ASCII punctuation and the articles
\texttt{a}, \texttt{an}, and \texttt{the}, and collapse whitespace. Matching is one-to-one,
so each slot contributes at most one true positive. We use no external alias dictionary,
substring matching, or semantic similarity scorer.

\subsubsection{BioASQ}
\label{app:bioasq}

BioASQ~\citep{krithara2023bioasq} contains biomedical
questions with expert-provided reference answers.

\noindent  \textbf{Input and gold-set construction.}
We use the official data splits, retaining 4,893 training
questions and 400 evaluation questions of both the factoid and
list types.

\noindent  \textbf{Answer matching.}
Training and evaluation use normalized exact matching against the accepted answer expressions supplied by the dataset:
we lowercase text, remove ASCII punctuation and the articles
\texttt{a}, \texttt{an}, and \texttt{the}, and collapse whitespace.
A prediction is correct if it matches an accepted expression
of a reference answer after normalization. Each reference
answer can be matched only once, so listing multiple expressions
of the same answer does not increase recall.

\subsubsection{MIMIC-III}
\label{app:mimic3}

We construct a diagnosis-coding task from
MIMIC-III~\citep{johnson2016mimic}, using hospital
discharge summaries as inputs and ICD-9 diagnoses as targets.
The prompt provides a menu of 50 diagnosis labels.

\noindent \textbf{Input and gold-set construction.}
We use discharge summaries and diagnosis codes from MIMIC-III v1.4.
We select the 50 most frequent diagnosis codes across all admissions
with discharge summaries before splitting the data.
Each admission's reference answer set contains the official titles of its
selected diagnosis codes. Following \citet{mullenbach2018caml}, we use hospital
admissions as examples. We construct a patient-level
split using seed 42, yielding 44,348 training and
5,006 evaluation admissions.

\noindent \textbf{Answer matching.}
Outputs are the ICD-9 \texttt{LONG\_TITLE} strings verbatim (e.g.\
\texttt{"Unspecified essential hypertension"}). The
menu shown to the model (below) is these 50 titles listed in a fixed
order (sorted alphabetically), identical across every example.

\subsection{Training Configuration}
\label{app:training}

The retained Tinker v4 configurations for the reported model families support the common settings in Table~\ref{tab:training-config}. The models are \texttt{Qwen/Qwen3-8B}, \texttt{Qwen/Qwen3-30B-A3B}, and
\texttt{openai/gpt-oss-20b}. The Qwen runs specify
\texttt{qwen3\_disable\_thinking}; gpt-oss uses
\texttt{gpt\_oss\_low\_reasoning}. LoRA is created with rank 32 through Tinker.

In all experiments, the training data are shuffled with seed 42 and used without replacement. Training is limited to 600 steps and stops
sooner if the available data are exhausted.

Sampling sets the generation limit and renderer stop
sequences; temperature, top-$p$, and top-$k$ otherwise use SDK defaults. Training combines task instructions and the question in one user message.

\begin{table}[htbp]
\centering
\small
\caption{Training configuration for the experiments.}
\label{tab:training-config}
\begin{tabular}{@{}ll@{}}
\toprule
Parameter & Value \\
\midrule
Base model & Qwen3-8B \\
Questions per batch & 32 \\
Responses per question ($G$) & 8 \\
Candidate budget ($M$) & 15 \\
Random seed & 42 \\
Smoothing parameter ($\varepsilon$) & 1 \\
Credit coefficients & 1 \\
Updates per rollout batch & 1 \\
Loss API & \texttt{importance\_sampling} \\
Fine-tuning method & LoRA, rank 32 \\
Learning rate & $2\times10^{-5}$ \\
Optimizer and parameters & Adam ($\beta_1{=}0.9$, $\beta_2{=}0.95$, $\epsilon{=}10^{-8}$) \\
Learning-rate schedule & Constant \\
Input truncation & MIMIC-III note only: 8,000 tokens \\
Maximum generation length & 12,288 tokens \\
Training sampling temperature & 1.0 \\
Other sampling parameters & top-$p=1.0$; top-$k$ unrestricted \\
\bottomrule
\end{tabular}
\end{table}

\subsection{Baseline Implementations}
\label{app:baselines}

\textbf{Shared configuration.}
All baselines use Qwen3-8B with rank-32 LoRA, a learning rate of $2\times10^{-5}$,
$G=8$ sampled responses per question, and a batch size of
$B=32$ questions. Each rollout batch receives one optimizer
update. Methods using the shared structured prompt adopt
a candidate budget of $M=15$.
Evaluation uses the fixed 5,000-case DDXPlus panel, greedy
decoding, a 2,048-token generation limit, and an 8,192-token
context limit.

\noindent \textbf{GRPO (direct).}
GRPO (direct) uses the direct-generation prompt and smoothed
final-set $F_1$ as the scalar reward. The group-centered
credit $A_{2,g}^{\mathrm G}$ is broadcast to all response
tokens.

\noindent  \textbf{GRPO (structured).}
GRPO (structured) uses the same \textsc{thinking/rethinking}
structure as SODA. The scalar
reward is smoothed final-set $F_1$, and the group-centered
credit $A_{2,g}^{\mathrm G}$ is broadcast to all response
tokens. This baseline isolates the effect of structured
deliberation from that of fine-grained credit assignment.

\noindent \textbf{Fixed-$K$}~\citep{puri2026mode}.
Fixed-$K$ instructs the model to generate exactly $K$ answers
and uses recall as the scalar reward. Responses receive zero
reward if the parsed answer count differs from $K$ or if
normalized answers contain duplicates. The budgets
$K\in\{6,9,12\}$ were fixed before evaluation.

\noindent \textbf{OAR-G}~\citep{li2026outcome}. OAR-G uses the answer content of the last \texttt{FINAL SET:} line as the outcome span. Following the hyperparameter configuration in the original paper, Gaussian perturbations of pre-answer response embeddings produce a clean-versus-perturbed outcome-distribution KL signal, with noise standard deviation $0.01$. Gradient $\times$ Input attribution scores undergo log transformation and min--max normalization, followed by bi-level reshaping with threshold $0.4$ and boost factor $2$. The resulting weights are normalized to mean one over attributed tokens, while answer and end tokens retain the scalar advantage. Responses without a detectable answer span fall back to uniform credit.

\noindent \textbf{GRPO-$\lambda$}~\citep{parthasarathi2025grpolambda}.
We implement the algorithm following
the default hyperparameter configuration: $\lambda=0.99$,
$\gamma=1$, clipping width $0.2$, reference-KL coefficient
$0.04$, a negative-advantage floor of $-0.1$, and a
gradient-norm cap of 1. We use the shared structured prompt
and group-mean-centered smoothed final-set $F_1$ as the advantage.

\subsection{Evaluation Protocol}
\label{app:evaluation}

\textbf{Generation protocol.} We generate one response per question using greedy decoding. It applies the tokenizer chat template to a system instruction and a user question, with model-specific thinking/reasoning options. Models are loaded in bfloat16 with a LoRA adapter. Generation and context limits are 2,048 and 8,192 tokens, respectively. The checkpoint diagnostics in Figure~\ref{fig:further-analysis} instead use a fixed 256-question test subset shuffled with seed 42, $G=8$, temperature $1$, top-$p=1$, and generation/context caps of
2,048/8,192 tokens. They preserve each method's training prompt layout and disable model thinking.

\noindent \textbf{Parsing and answer matching.} The parser extracts the last \texttt{FINAL SET} line. Candidate and verdict indices use their last parsed occurrence. Equivalent but textually different answers can remain and count as unmatched predictions after one-to-one gold-slot matching. DDXPlus training and evaluation use normalized exact matching against the reference labels. For datasets whose
references provide multiple accepted forms per gold slot, a prediction may match any of those forms.

\noindent \textbf{Metric aggregation.} Precision, recall, and $F_1$ are computed per question and macro-averaged.
Pool recall is averaged over all evaluation questions. $\rho$ is computed across questions from final-set size and gold-slot count, using average ranks for ties.

\section{Prompts and Response Formats}
\label{app:prompts}

\subsection{Response Formats}
\label{app:response-prompts}

Dataset-specific task instructions (Appendix~\ref{app:dataset-inputs})
are combined with the response-format instructions below: the dataset part
supplies the case/question text (and, for MIMIC-III, the label menu), and
the instructions below specify how the model must structure its answer.

\noindent \textbf{Direct generation}.
The GRPO (direct) baseline generates the final answer set without intermediate structure.

\begin{promptbox}
\small
\begin{verbatim}
You are given a problem whose answer is a SET of one or more
distinct answers.

Think step by step about which answers are correct. Some
questions have a single correct answer, others have many --
decide how many apply.

End with the last line exactly in this format:
FINAL SET: first answer; second answer
The FINAL SET line must contain ONLY the answers, separated by
semicolons, with no explanation and no numbering. Include every
answer you judge correct and nothing else.

Write everything as plain text. Do not use JSON, tool calls, or
code blocks.

[dataset-specific input]
\end{verbatim}
\end{promptbox}

\noindent  \textbf{Structured prompt}. SODA and all the structured baselines use the same candidate--selection format described in full in
Section~\ref{sec:generation}: \texttt{THINKING}, \texttt{CANDIDATE},
\texttt{RETHINKING}, \texttt{VERDICT}, and \texttt{FINAL SET}.

\begin{promptbox}
\small
\begin{verbatim}
You are given a problem whose answer is a SET of one or more
distinct answers.

Write your response in exactly this structure:

Step 1 -- Think step by step about which answers are plausible,
considering different interpretations and lines of evidence.

Then list exactly 15 candidate answers, one per line, RANKED
from most likely to least likely, in exactly this format:
CANDIDATE 1: most likely answer
CANDIDATE 2: next most likely answer
CANDIDATE 3: ...
Give all 15 even if you are unsure about the later ones -- this
is a shortlist to choose from, not your answer. Each candidate
must be a short answer phrase (a few words), not a sentence or
explanation. Candidates must be genuinely different answers, not
paraphrases, restatements, or qualified variants of each other.

Step 2 -- Write a line saying only RETHINKING: and below it
re-examine each candidate on its own merits.

Then output one verdict line per candidate, in this format:
VERDICT 1: keep
VERDICT 2: drop
VERDICT 3: ...
Write keep only if you judge that candidate genuinely correct;
otherwise write drop. Work through them one at a time, deciding
each on its own merits. How many you keep is entirely your
decision -- some questions have a single correct answer, others
have many.

End with the last line exactly in this format:
FINAL SET: first kept answer; second kept answer
The FINAL SET line must list exactly the candidates you marked
keep, separated by semicolons, with no explanation and no
numbering.

Write everything as plain text. Do not use JSON, tool calls, or
code blocks.

[dataset-specific input]
\end{verbatim}
\end{promptbox}

\noindent \textbf{Fixed-$K$.}
The Fixed-$K$ baseline (Appendix~\ref{app:baselines})
requests exactly $K$ distinct answers, with $K\in\{6,9,12\}$ substituted
for \texttt{\{K\}} in the prompt below.

\begin{promptbox}
\small
\begin{verbatim}
You are given a problem whose answer is a SET of one or more
distinct answers.

Think step by step about which answers are correct.

End with the last line exactly in this format:
FINAL SET: first answer; second answer
The FINAL SET line must contain ONLY the answers, separated by
semicolons, with no explanation and no numbering. Give exactly
{K} distinct answers you judge correct -- no more, no fewer, and
no repeats or rephrasings of the same answer.

Write everything as plain text. Do not use JSON, tool calls, or
code blocks.

[dataset-specific input]
\end{verbatim}
\end{promptbox}

\subsection{Dataset-Specific Inputs}
\label{app:dataset-inputs}

The following task inputs are combined with the response instructions
above. Dataset construction and reference answers are described in
Appendix~\ref{app:datasets}.

\noindent \textbf{DDXPlus.}
The model receives the clinical case in the following format. The pathology vocabulary is not included in the prompt.

\begin{promptbox}
\small
\begin{verbatim}
Age: <age>
Sex: <sex>

Symptoms:
- <finding question>: <value>
- ...

Antecedents:
- <finding question>: <value>
- ...
\end{verbatim}
\end{promptbox}

\noindent \textbf{ProtoQA.}
The \texttt{[dataset-specific input]} placeholder in Appendix~\ref{app:response-prompts}
is filled with ProtoQA's stripped \texttt{normalized-question} field, e.g.\
\texttt{"At the beach, name something that might protect you from the
sun."}

\noindent \textbf{BioASQ.}
The \texttt{[dataset-specific input]} placeholder in Appendix~\ref{app:response-prompts}
is filled with the BioASQ question text verbatim, e.g.\ \texttt{"Which gene
therapies are under investigation for Duchenne muscular dystrophy?"}

\noindent \textbf{MIMIC-III.} The full $50$-title menu is the $50$ most frequent ICD-9 \texttt{LONG\_TITLE}
strings selected from the full eligible corpus as described above; we do not reproduce all $50$
here for space but they are fully determined by that selection rule and are
released with the code.
\begin{promptbox}
\small
\begin{verbatim}
Possible diagnoses (choose only from this list; use the exact
wording given):
- <diagnosis title 1>
- <diagnosis title 2>
- ...
- <diagnosis title 50>

The following is a hospital discharge summary for one inpatient
admission. Based on it, identify which of the diagnoses above
apply to this admission.

[discharge summary]
\end{verbatim}
\end{promptbox}

\subsection{Motivating-Study Prompts}
\label{app:motivation-prompts}

We evaluate Qwen3-8B without task-specific training under three prompting settings.
The exact prompts are reproduced below, with placeholders
indicating where each clinical case is inserted. Results and generation
and parsing settings appear in Appendix~\ref{app:prompting-results}.

\paragraph{Direct Generate.} The model generates an answer set directly, as a single user
turn (system and case are not separated). The reported count is the number of
answers in the parsed \texttt{FINAL SET} line.

\begin{promptbox}
\small
\begin{verbatim}
You are given a problem whose answer is a SET of one or more
distinct answers.

Think step by step about which answers are correct. Some
questions have a single correct answer, others have many --
decide how many apply.

End with the last line exactly in this format:
FINAL SET: first answer; second answer
The FINAL SET line must contain ONLY the answers, separated by
semicolons, with no explanation and no numbering. Include every
answer you judge correct and nothing else.

Write everything as plain text. Do not use JSON, tool calls, or
code blocks.

[clinical case]
\end{verbatim}
\end{promptbox}

\paragraph{Count.} The model estimates the number of diagnoses without
naming them, as a single user turn. The reported count is the first integer
parsed from the response.

\begin{promptbox}
\small
\begin{verbatim}
You will be shown a patient case (demographics and symptoms).
Based on it, estimate how many DISTINCT diagnoses a clinician
would consider plausible as part of the differential for this
case.

Answer with ONLY a single integer on its own, nothing else --
no explanation, no range, no words.

Case:
[clinical case]

Number of plausible diagnoses:
\end{verbatim}
\end{promptbox}

\paragraph{Propose--Select.}
The untrained model uses the candidate--selection prompt in
Appendix~\ref{app:response-prompts}, with $M=15$, and returns the candidates
marked keep. The reported count is the parsed final-set size.

\section{Additional Results and Analyses}
\label{app:results}

\subsection{Additional Prompting Results}
\label{app:prompting-results}
Table~\ref{tab:motivation-quality} supplements the three settings in
Section~\ref{sec:motivation}. \textit{Propose--Select} improves recall and $F_1$
over \textit{Direct Generate} with slightly lower precision, while final-set cardinality
correlation remains weak. Count prediction has a higher correlation, but its predictions concentrate on a few values. Full prompts appear in
Appendix~\ref{app:motivation-prompts}.

All settings use Qwen3-8B without additional training, with greedy decoding and non-thinking mode. Figure~\ref{fig:cardinality}(a,b), Table~\ref{tab:motivation-quality}, and the two untrained generation rows in Table~\ref{tab:main-results} exclude empty or unparseable outputs, retaining 4,686 cases
for \textit{Direct Generate} and all 5,000 for \textit{Propose--Select}.
The reported generation metrics are therefore conditional on a nonempty parsed output; the retained samples differ between methods.

\begin{table}[htbp]
\centering
\small
\caption{Supplementary prompting results, excluding empty or unparseable generation outputs. $|S|$ is the mean final-set size for \textit{Direct Generate} and \textit{Propose--Select}, and the mean stated estimate for \textit{Count}. $\rho$ is its correlation with gold-set size.}
\label{tab:motivation-quality}
\begin{tabular}{@{}lccccc@{}}
\toprule
Setting & $|S|$ & $\rho$ & Precision & Recall & $F_1$ \\
\midrule
\textit{Direct Generate}          & 3.19 & 0.06 & 0.289 & 0.132 & 0.150  \\
\textit{Propose--Select} & 5.70 & 0.03 & 0.270 & 0.180 & 0.171\\
\textit{Count}             & 9.67 & 0.31 & $-$ & $-$ & $-$ \\
\bottomrule
\end{tabular}
\end{table}

\subsection{Additional Ablation Results}

Table \ref{tab:full-credit-configurations} supplements the ablation study in the main paper by checking the effect of centering strategy: for each configuration, we compare Group and Bucket
    centering for \textsc{rethinking} and outcome credits.
    Group subtracts the mean final-set utility over all
    responses to the same question. Bucket ranks responses
    by candidate-pool ceiling $F_1$ as a proxy for overall quality, divides them into lower and
    upper halves, and subtracts the mean final-set utility
    within each half. \textsc{Thinking} scores always use full-group centering; local credits remain uncentered and unstandardized.

With local credits enabled, bucket centering provides no additional benefit over group centering.
One possible explanation is that fine-grained credits already
evaluate structured decisions in context, leaving bucket
centering to affect only the free-form rethinking and outcome
spans.
Its benefit may therefore be limited, while splitting the group
reduces the number of responses used to estimate each baseline.
These results support group centering for SODA.

\begin{table}[h]
\centering
\small
\setlength{\tabcolsep}{3.5pt}
\renewcommand{\arraystretch}{1.18}
\caption{Ablation of local credits and centering strategies
on DDXPlus with Qwen3-8B.
A checkmark ($\checkmark$) indicates that local credits are enabled; otherwise, those tokens retain the group-relative credit.
Free-form span utilities remain unchanged.
The gray row marks the SODA setting used in the main experiments.
Bold and underlined values indicate the best and second-best
quality and correlation scores across configurations,
respectively.}
\label{tab:full-credit-configurations}
\begin{NiceTabular*}{\linewidth}{@{\extracolsep{\fill}}ccccccccc@{}}
\CodeBefore
  \rowcolor{gray!15}{6}
\Body
\toprule
& \multicolumn{2}{c}{Local credit}
& Proposal quality
& \multicolumn{3}{c}{Answer-set quality}
& \multicolumn{2}{c}{Set-size behavior} \\
\cmidrule(lr){2-3}
\cmidrule(lr){4-4}
\cmidrule(lr){5-7}
\cmidrule(l){8-9}
Centering & Thinking & Rethinking
& Pool recall
& $F_1$ & Precision & Recall
& Mean $|S|$ & Spearman $\rho$ \\
\midrule
\multirow{4}{*}{Group}
& &
& 0.595
& 0.570 & 0.698 & 0.518 & 6.79 & 0.852 \\
& & $\checkmark$
& \textbf{0.633}
& 0.614 & 0.754 & 0.559 & 6.98 & 0.860 \\
& $\checkmark$ &
& 0.621
& 0.636 & 0.800 & 0.557 & 6.40 & \underline{0.890} \\
& $\checkmark$ & $\checkmark$
& \underline{0.628}
& \textbf{0.657} & \textbf{0.821} & \textbf{0.580}
& 6.48 & 0.887 \\
\midrule
\multirow{4}{*}{Bucket}
& &
& 0.610
& 0.584 & 0.682 & 0.549 & 7.56 & 0.854 \\
& & $\checkmark$
& 0.597
& 0.604 & 0.764 & 0.533 & 6.45 & 0.868 \\
& $\checkmark$ &
& 0.621
& 0.637 & 0.780 & \underline{0.568} & 6.54 & \textbf{0.893} \\
& $\checkmark$ & $\checkmark$
& 0.603
& \underline{0.639} & \underline{0.813} & 0.560 & 6.25 & 0.874 \\
\bottomrule
\end{NiceTabular*}
\end{table}

\subsection{Sensitivity to Reasoning Structure}
\label{app:reasoning-structure}

{
To assess sensitivity to the predefined reasoning structure, we evaluate two
variants on DDXPlus with Qwen3-8B: \textit{immediate verification}, which
verifies each candidate immediately after generating it, and
\textit{no separate reflection}, which generates the complete candidate pool
and then issues keep/drop verdicts without a separate reflection passage.
Both variants retain fine-grained credits, with the prompt and credit-to-span mapping
adapted to their output structure. They use the main configuration's
candidate budget ($M=15$) and training configuration.
}

\begin{table}[htbp]
\centering

\small
\setlength{\tabcolsep}{3pt}
\renewcommand{\arraystretch}{1.18}
\caption{Reasoning-structure comparison on DDXPlus with Qwen3-8B.
All structures request $M=15$ candidates. }
\label{tab:reasoning-structure}
\begin{tabular*}{\linewidth}{@{\extracolsep{\fill}}lcccccc@{}}
\toprule
& Proposal quality
& \multicolumn{3}{c}{Answer-set quality}
& \multicolumn{2}{c}{Set-size behavior} \\
\cmidrule{2-2}
\cmidrule{3-5}
\cmidrule{6-7}
Method
& Pool recall
& $F_1$ & Precision & Recall
& Mean $|S|$ & Spearman $\rho$ \\
\midrule
Proposed two-stage structure & \textbf{0.628} & \textbf{0.657}
& \textbf{0.821} & \textbf{0.580} & 6.48 & \textbf{0.89} \\
Immediate verification & 0.626 & 0.618 & 0.790 & 0.542 & 6.07 & 0.84 \\
No separate reflection & 0.616 & 0.526 & 0.788 & 0.435 & 4.83 & 0.70 \\
\bottomrule
\end{tabular*}
\end{table}

{
Table~\ref{tab:reasoning-structure} shows that the proposed two-stage structure
achieves the highest final-set $F_1$ among the compared checkpoints.
Pool recall differs by only 1.15 percentage points, while larger differences
emerge in final-set selection. In particular, the no-reflection variant
selects a smaller set on average and has lower final-set recall and $F_1$,
despite similar candidate-pool coverage.

These observations are consistent with our motivation for separating
proposal from reflection: candidates must be evaluated jointly because
their contributions depend on overlapping coverage, redundancy, and the
precision--recall tradeoff. Generating the complete pool before reflection
allows selection decisions to account for these interactions. Omitting
reflection retains credit on individual verdicts but removes the explicit
reasoning passage in which the model can reconsider candidate interactions
before making those decisions.
}

\subsection{Sensitivity to Candidate Count}
\label{app:candidate-budgets}

\paragraph{Test-time candidate budgets.}

Table~\ref{tab:candidate-budget} reports answer-set quality and set-size
behavior as the test-time candidate budget varies for the fixed trained
policies.
We uniformly sample 1,000 questions without replacement from the held-out set. Empty or unparseable
outputs remain in the evaluation. The sweep holds the trained policies
fixed and varies only the requested candidate budget within its local evaluation pipeline.

\begin{table}[!h]
\centering
\small
\setlength{\tabcolsep}{5pt}
\renewcommand{\arraystretch}{1.15}
\caption{Performance under different test-time candidate budgets on a
fixed random subset of 1,000 DDXPlus test questions (seed 42).
All methods and budgets use the same subset. Policies trained with
$M=15$ are evaluated without further training.}
\label{tab:candidate-budget}
\begin{tabular*}{\linewidth}{@{\extracolsep{\fill}}clccccc@{}}
\toprule
& & \multicolumn{3}{c}{Answer-set quality}
& \multicolumn{2}{c}{Set-size behavior} \\
\cmidrule(lr){3-5}
\cmidrule(l){6-7}
$M_{\mathrm{test}}$ & Method
& $F_1$ & Precision & Recall
& Mean $|S|$ & Spearman $\rho$ \\
\midrule
\multirow{2}{*}{5}
& GRPO (structured) & 0.428 & 0.782 & 0.325 & 3.14 & 0.676 \\
& SODA & \textbf{0.512} & \textbf{0.903} & \textbf{0.390} & 3.15 & \textbf{0.728} \\
\midrule
\multirow{2}{*}{10}
& GRPO (structured) & 0.500 & 0.732 & 0.413 & 5.04 & 0.774 \\
& SODA & \textbf{0.631} & \textbf{0.850} & \textbf{0.533} & 5.44 & \textbf{0.858} \\
\midrule
\multirow{2}{*}{15}
& GRPO (structured) & 0.511 & 0.709 & 0.435 & 5.68 & 0.786 \\
& SODA & \textbf{0.647} & \textbf{0.818} & \textbf{0.569} & 6.37 & \textbf{0.878} \\
\midrule
\multirow{2}{*}{20}
& GRPO (structured) & 0.507 & 0.687 & 0.439 & 5.98 & 0.789 \\
& SODA & \textbf{0.648} & \textbf{0.797} & \textbf{0.582} & 6.77 & \textbf{0.872} \\
\midrule
\multirow{2}{*}{30}
& GRPO (structured) & 0.504 & 0.680 & 0.441 & 6.17 & 0.771 \\
& SODA & \textbf{0.640} & \textbf{0.769} & \textbf{0.585} & 7.04 & \textbf{0.875} \\
\bottomrule
\end{tabular*}
\end{table}

\paragraph{Sensitivity to training-time candidate counts.}
\label{app:training-candidate-count}
{
To investigate sensitivity to the predefined training candidate count, we
additionally train SODA with $M_{\mathrm{train}}=10$ on DDXPlus
using Qwen3-8B. We evaluate the resulting model
at $M_{\mathrm{test}}\in\{5,10,15,20,30\}$ using same evaluation configuration.}

\begin{table}[htbp]
\centering

\small
\setlength{\tabcolsep}{3.5pt}
\renewcommand{\arraystretch}{1.12}
\caption{Candidate-budget sensitivity of SODA trained with
$M_{\mathrm{train}}=10$ on DDXPlus with Qwen3-8B. }
\label{tab:candidate-budget-m10}
\begin{tabular*}{\linewidth}{@{\extracolsep{\fill}}ccccccc@{}}
\toprule
& Proposal quality
& \multicolumn{3}{c}{Answer-set quality}
& \multicolumn{2}{c}{Set-size behavior} \\
\cmidrule{2-2}
\cmidrule{3-5}
\cmidrule{6-7}
$M_{\mathrm{test}}$
& Pool recall
& $F_1$ & Precision & Recall
& Mean $|S|$ & Spearman $\rho$ \\
\midrule
5 & 0.450 & 0.499 & \textbf{0.841} & 0.388 & 3.45 & 0.72 \\
10 & 0.553 & 0.584 & \underline{0.781} & 0.497 & 5.46 & \underline{0.86} \\
15 & 0.569 & \textbf{0.589} & 0.756 & 0.513 & 5.99 & \textbf{0.86} \\
20 & \textbf{0.570} & \underline{0.587} & 0.740 & \textbf{0.520} & 6.23 & 0.85 \\
30 & \underline{0.569} & 0.580 & 0.731 & \underline{0.516} & 6.28 & 0.84 \\
\bottomrule
\end{tabular*}
\end{table}

{
As shown in Table~\ref{tab:candidate-budget-m10}, final-set $F_1$ stays
within 0.580--0.589 for inference budgets from 10 to 30, whereas the
smallest budget limits pool recall and yields
lower $F_1$. Increasing the budget beyond 10 primarily trades precision
for recall, with little change in $F_1$. Within this sweep, precise inference-time tuning is unnecessary
once the candidate budget is sufficient.

Although this model performs below the original $M_{\mathrm{train}}=15$
setting, its $F_1$ of 0.584 using only 10 candidates at inference remains
numerically higher than all baselines in Table~\ref{tab:main-results}. These results show that SODA's
performance advantage is also observed with a smaller training candidate
count.
}

\subsection{Robustness to Semantic Evaluation}
\label{app:semantic-evaluation}

{
To assess whether the observed gains depend on canonical answer wording, we conduct an independent semantic evaluation on ProtoQA, which admits open-ended answers and for which our original evaluation uses normalized exact matching without an external alias dictionary.
We re-score predictions from the untrained model, GRPO (structured), and SODA. We use DeepSeek-v4-pro  as an external judge. The judge receives the question, predicted answers, and supplied reference answers. It is instructed to accept synonyms and equivalent paraphrases.
}

\begin{table}[htbp]
\centering

\small
\setlength{\tabcolsep}{10pt}
\renewcommand{\arraystretch}{1.12}
\caption{Exact and semantic matching on ProtoQA.}
\label{tab:semantic-evaluation}
\begin{tabular}{@{}lcc@{}}
\toprule
Method & Exact-match $F_1$ & Semantic-match $F_1$ \\
\midrule
Untrained model & 19.73 & 34.90 \\
GRPO (structured) & {31.20} & {44.38} \\
SODA & \textbf{33.16} & \textbf{47.42} \\
\bottomrule
\end{tabular}
\end{table}

{
While semantic matching increases $F_1$ for all three models, the observed gains of SODA persist when semantically equivalent answers receive credit and are not solely due to canonical-string
matching.
}

\subsection{Final-Set Consistency}
\label{app:final-set-consistency}

{
Because LLMs generate responses autoregressively without explicitly enforcing consistency across output spans, the model's keep/drop verdicts can disagree with its reported \texttt{FINAL SET}.
We audit outputs from the final Qwen3-8B checkpoints of
SODA and GRPO (structured) on DDXPlus. For each response, we reconstruct the
selected set from the candidates and their keep/drop verdicts.
}

\begin{table}[htbp]
\centering

\small
\setlength{\tabcolsep}{5pt}
\renewcommand{\arraystretch}{1.15}
\caption{Final-set consistency audit on DDXPlus.
All entries are percentages. }
\label{tab:final-set-consistency}
\begin{tabular}{@{}lccc@{}}
\toprule
Method & \shortstack{Set disagreement}
& Reported-set $F_1$ & Reconstructed-set $F_1$ \\
\midrule
SODA & 2.95 & 64.46 & 64.60 \\
GRPO (structured) & 1.35 & 50.88 & 50.82 \\
\bottomrule
\end{tabular}
\end{table}

\begin{samepage}
{
In this audit, fewer than 3\% of outputs from either method exhibit set
disagreement or malformation (Table~\ref{tab:final-set-consistency}).
Reconstruction changes $F_1$ by at most 0.14 percentage points and
preserves SODA's advantage. For outputs with valid
candidate/verdict mappings, inconsistencies can be detected by a
low-cost deterministic check and resolved by reconstructing the final
set from the verdicts, without additional model generation.
\par}
\end{samepage}

\subsection{Direct GRPO Comparisons Beyond the Main Setting}
\label{app:direct-grpo-generalization}

{
We extend the direct-GRPO comparison to MIMIC-III with Qwen3-8B and
DDXPlus with Qwen3-30B-A3B, covering an additional task and backbone.
Table~\ref{tab:direct-grpo-generalization} reports final-set quality and
set-size behavior.
}

{
SODA achieves higher final-set $F_1$ in both comparisons.
The larger difference on Qwen3-30B-A3B is accompanied by higher recall
and a stronger association between predicted and reference set sizes.
}

\begin{table}[htbp]
\centering

\small
\setlength{\tabcolsep}{3pt}
\renewcommand{\arraystretch}{1.12}
\caption{Additional direct-GRPO comparisons. Pool recall is not applicable
to direct GRPO, which does not generate a separate candidate pool.}
\label{tab:direct-grpo-generalization}
\begin{tabular*}{\linewidth}{@{\extracolsep{\fill}}lcccccc@{}}
\toprule
& Proposal quality
& \multicolumn{3}{c}{Answer-set quality}
& \multicolumn{2}{c}{Set-size behavior} \\
\cmidrule{2-2}\cmidrule{3-5}\cmidrule{6-7}
Method & Pool recall & $F_1$ & Precision & Recall & Mean $|S|$ & Spearman $\rho$ \\
\midrule
\multicolumn{7}{l}{\textit{MIMIC-III, Qwen3-8B}} \\
GRPO (direct) & $-$ & 0.593 & 0.581 & 0.673 & 5.40 & 0.706 \\
SODA & 0.860 & 0.606 & 0.599 & 0.679 & 5.14 & 0.699 \\
\midrule
\multicolumn{7}{l}{\textit{DDXPlus, Qwen3-30B-A3B}} \\
GRPO (direct) & $-$ & 0.216 & 0.490 & 0.166 & 2.46 & 0.061 \\
SODA & 0.567 & 0.500 & 0.622 & 0.480 & 6.35 & 0.589 \\
\bottomrule
\end{tabular*}
\end{table}

\section{Illustrative Reasoning Structure}
\label{app:reasoning-examples}

We use a MIMIC-III output for the structural illustration. The original wording and indices are preserved, with \texttt{[...]} marking omissions. The explanatory paragraphs are free-form spans; the individual \texttt{CANDIDATE} and \texttt{VERDICT} lines are the units used for local attribution. A candidate's supporting analysis can involve several observations, while its local edit changes only the structured scoring object.

\begin{promptbox}
\small
\raggedright
THINKING:\par
The clinical presentation involves a 73-year-old woman with a history of atrial fibrillation on anticoagulation, a prior myocardial bridge stent with bleeding, and a recent pericardial effusion with tamponade. The key findings include a large pericardial effusion, tamponade physiology, and the presence of a clot in the pericardial space.
{[...]}\par\medskip
{CANDIDATE 1: Pericardial effusion}\par
{CANDIDATE 2: Pleural effusion}\par
{CANDIDATE 3: Atrial fibrillation}\par
{CANDIDATE 4: Acute kidney failure, unspecified}\par
{[...]}\par
\medskip
{RETHINKING:}\par
{[...]} The patient has a history of atrial fibrillation, supported by the EKG findings. {[...]} Hyperkalemia and hyponatremia are not clearly supported by the lab values, and there is no direct evidence of acute respiratory failure or acute kidney failure. {[...]}\par\medskip
{VERDICT 1: keep}\par
{VERDICT 2: keep}\par
{VERDICT 3: keep}\par
{VERDICT 4: drop}\par
{[...]}\par
\medskip
{FINAL SET: Pericardial effusion;Pleural effusion;Atrial fibrillation}\par
\end{promptbox}

\end{document}